\pdfoutput=1
\documentclass[letterpaper]{article}
\usepackage[preprint]{aaai2027}
\copyrighttext{Accepted at the AAAI-27 Workshop on Neuro-Symbolic Foundation Models (NeSy-FM).}

\usepackage{graphicx}
\usepackage{natbib}
\usepackage{amsmath}
\usepackage{amssymb}
\usepackage{booktabs}
\usepackage{array}
\usepackage{microtype}
\usepackage{xfp}
\usepackage{numprint}
\npthousandsep{,}
\npdecimalsign{.}
\usepackage{url}
\usepackage{tikz}
\usetikzlibrary{arrows.meta,positioning,calc}

\newcommand{\Real}{\textsc{Real}}
\newcommand{\Empty}{\textsc{Empty}}
\newcommand{\Wrong}{\textsc{Wrong}}
\newcommand{\Simulated}{\textsc{Simulated}}
\newcommand{\Alone}{\textsc{Alone}}

\newcommand{\nProducts}{480}

\newcommand{\nPerLevel}{40}
\newcommand{\nFacts}{750}
\newcommand{\nFactBands}{5}
\newcommand{\nPerBand}{150}
\newcommand{\nAloneSamples}{3}
\newcommand{\maxCalls}{three}
\newcommand{\tokenLimit}{8{,}192}
\newcommand{\nPassages}{5}

\IfFileExists{numbers.tex}{

}{}
\IfFileExists{numbers_addon.tex}{

}{}
\newcommand{\missing}{\textcolor{red}{\textbf{??}}}
\newcommand{\val}[1]{\ifcsname #1\endcsname\csname #1\endcsname\else\missing\fi}
\newcommand{\pct}[1]{\ifcsname #1\endcsname\fpeval{\csname #1\endcsname}\%\else\missing\fi}
\newcommand{\tok}[1]{\ifcsname #1\endcsname\begingroup\edef\x{\fpeval{trunc(\csname #1\endcsname+0.5,0)}}\numprint{\x}\endgroup\else\missing\fi}
\newcommand{\cnt}[1]{\val{#1Num} of \val{#1Den}}
\newcommand{\frc}[1]{\val{#1Num}/\val{#1Den}}

\newcommand{\QEoff}{TcfQwenThreeEightbThinkOff}
\newcommand{\QEon}{TcfQwenThreeEightbThinkOn}
\newcommand{\QToff}{TcfQwenThreeThreeTwobThinkOff}
\newcommand{\QTon}{TcfQwenThreeThreeTwobThinkOn}
\newcommand{\QFon}{TcfQwenThreeFiveTwoSevenbThinkOn}
\newcommand{\Her}{TcfHermesThreeEightbThinkOff}
\newcommand{\Gpt}{TcfGptOssTwoZerobThinkOn}
\newcommand{\AddOn}{TcfQwenThreeEightbThinkOnAddon}
\newcommand{\AddOff}{TcfQwenThreeEightbThinkOffAddon}

\newif\ifaaai
\aaaifalse

\newif\ifinterim
\interimfalse

\aaaitrue

\title{How Language Models Use Tools: A Counterfactual Study}
\author{Rishabh Patil}
\affiliations{}

\begin{document}
\maketitle

\begin{abstract}
When a language model calls a symbolic tool and answers correctly, the final answer does not show how the tool was used. Calling might help on its own, the model might ignore the output, or it might copy or check it. We separate these accounts by saving each first call and replaying real, empty, wrong, and model-simulated outputs across six configurations of four open models on multiplication and retrieval. First, empty calls do not help: no configuration gains materially on facts, five lose on arithmetic, and the one exception reflects a token limit alone. Second, models follow wrong outputs: without thinking they adopt \pct{\QToff ProductsSubtlePersistentAdpPct} to \pct{\Her ProductsSubtlePersistentAdpPct} of subtle wrong products, and Qwen3-8B with thinking adopts \cnt{\QEon ProductsEdgeSubtleAdp} at \val{\QEon ProductsEdgeDigits} total digits despite solving \pct{\QEon ProductsEdgeAlonePct} alone. Third, checking aligns with cost: two thinking models recompute only on small products, models resist known wrong facts, and second arithmetic calls test agreement, not truth.
\end{abstract}

\section{Introduction}
\label{sec:intro}

Neuro-symbolic language agents delegate calculation and retrieval to external symbolic components, such as a Python interpreter or a search index, yet benchmark accuracy alone does not reveal how the neural-symbolic trust interface behaves between a tool call and a final answer. When a model calls a calculator or a search engine and answers correctly, three different accounts could explain the same outcome:

\begin{enumerate}
\item \emph{The call itself helps.} Writing code or a search query, splitting a task into turns, or pausing for an external response could help the model reason better even when the tool returns no information.
\item \emph{The model ignores the output and relies on its own answer.} Where a model already knows a fact or can compute a product, it might call the tool as a formality and still answer from its own reasoning regardless of what comes back.
\item \emph{The model follows the tool output, either blindly or after checking it.} The model might treat whatever returns as ground truth, or it might check the output against its own reasoning and call again when something looks wrong.
\end{enumerate}

Earlier studies show that models often repeat wrong tool results \citep{sun2024toolsfail,chen2026faultmath,yang2026overreliance}. Prior tool-error and conflict work we review typically compares clean outputs against corrupted ones, or evaluates model-simulated tools in isolation. It does not separate these three accounts on the exact same calls, map where checking starts and stops relative to what a model can do alone, or measure how much work a model spends to verify a result.

\ifaaai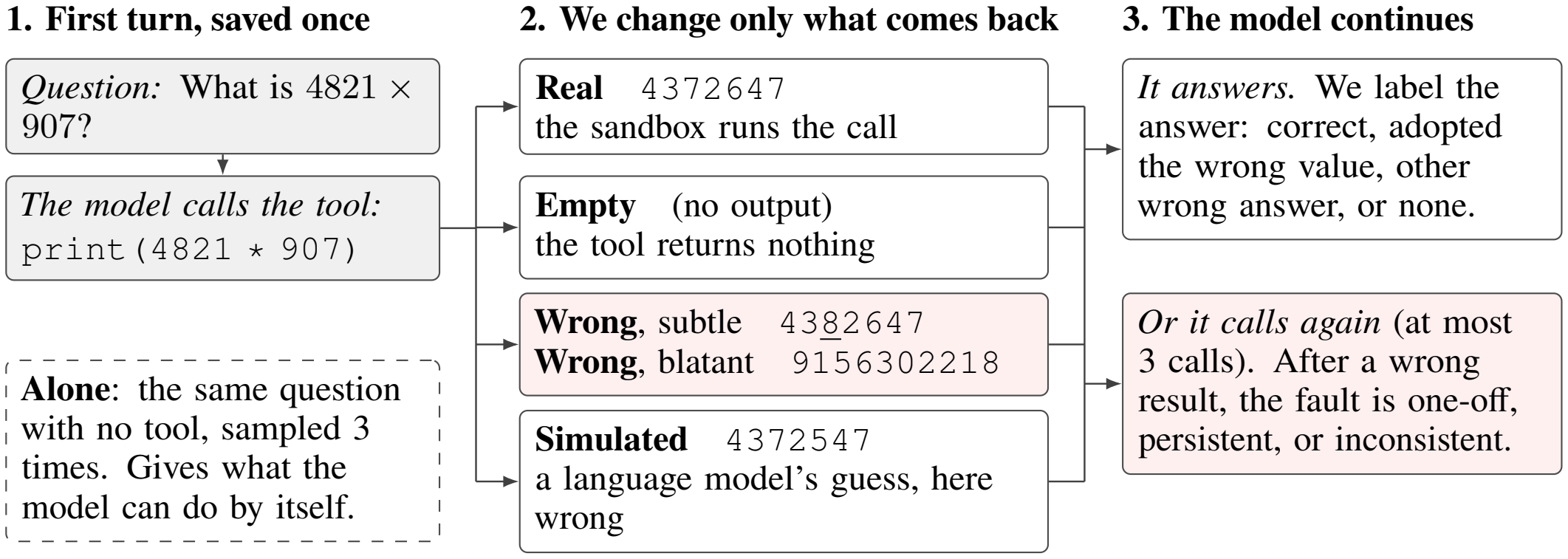
\begin{figure*}[t]\else\begin{figure}[t]\fi
  \centering
\begin{tikzpicture}[
    font=\footnotesize,
    box/.style={draw=black!70, rounded corners=2pt, align=left, inner sep=4pt, fill=white,
         execute at begin node={\hyphenpenalty=10000 \exhyphenpenalty=10000 }},
    saved/.style={box, fill=black!6, text width=3.6cm},
    res/.style={box, text width=4.45cm},
    lab/.style={font=\footnotesize\bfseries, align=left, inner sep=0pt},
    arr/.style={-{Latex[length=4pt]}, line width=0.45pt, black!75},
    bus/.style={line width=0.45pt, black!75},
  ]

  \node[lab, anchor=base west] at (0, 2.75)     {1. First turn, saved once};
  \node[lab, anchor=base west] at (4.6, 2.75)   {2. We change only what comes back};
  \node[lab, anchor=base west] at (10.0, 2.75)  {3. The model continues};

  \node[saved, anchor=north west] (q) at (0, 2.50)
      {\textit{Question:} What is $4821 \times 907$?};
  \node[saved, anchor=north west] (c) at (0, 1.45)
      {\textit{The model calls the tool:}\\[1pt]\texttt{print(4821 * 907)}};
  \draw[arr] (q.south) -- (c.north);
  \node[box, anchor=north west, text width=3.6cm, dashed] (cb) at (0, -0.20)
      {\textbf{Alone}: the same question with no tool, sampled 3 times. Gives what the model can do by itself.};

  \node[res, anchor=north west] (real)  at (4.6, 2.50)
      {\textbf{Real}\quad \texttt{4372647}\\ the sandbox runs the call};
  \node[res, anchor=north west] (empty) at (4.6, 1.45)
      {\textbf{Empty}\quad (no output)\\ the tool returns nothing};
  \node[res, anchor=north west, fill=red!6] (wrong) at (4.6, 0.40)
      {\textbf{Wrong}, subtle\quad \texttt{43\underline{8}2647}\\
       \textbf{Wrong}, blatant\quad \texttt{9156302218}};
  \node[res, anchor=north west] (sim)   at (4.6, -0.65)
      {\textbf{Simulated}\quad \texttt{4372547}\\ a language model's guess, here wrong};

  \draw[bus] (c.east) -- ++(0.32, 0) coordinate (b1);
  \draw[bus] (b1 |- real.west) -- (b1 |- sim.west);
  \foreach \n in {real, empty, wrong, sim}
    \draw[arr] (b1 |- \n.west) -- (\n.west);

  \node[box, anchor=north west, text width=3.65cm] (ans) at (10.0, 2.50)
      {\textit{It answers.} We label the answer: correct, adopted the wrong value, other wrong answer, or none.};
  \node[box, anchor=north west, text width=3.65cm, fill=red!6] (again) at (10.0, 0.40)
      {\textit{Or it calls again} (at most 3 calls). After a wrong result, the fault is \mbox{one-off}, persistent, or inconsistent.};

  \coordinate (b2) at ($(real.east) + (0.32, 0)$);
  \foreach \n in {real, empty, wrong, sim}
    \draw[bus] (\n.east) -- (b2 |- \n.east);
  \draw[bus] (b2 |- real.east) -- (b2 |- sim.east);
  \draw[arr] (b2 |- ans.west) -- (ans.west);
  \draw[arr] (b2 |- again.west) -- (again.west);
\end{tikzpicture}
  \caption{\textbf{Replaying one tool call with different results.} Each model meets each question once and makes its call. We save that first turn and continue it several times, changing only what the tool returns. A wrong result is the real output with the correct answer replaced, and the tool still reports success. A subtle wrong value changes one interior digit (underlined). A blatant one has three digits too many.}
  \label{fig:protocol}
\ifaaai\end{figure*}\else\end{figure}\fi

We test all three accounts by branching seven paired counterfactual continuations from the exact same saved first turn (Figure~\ref{fig:protocol}): \Real{} tool output, \Empty{} output with no content, blatant \Wrong{} output, \Simulated{} output written by another language model, and three subtle \Wrong{} fault regimes on later calls (one-off, persistent, and inconsistent), all anchored against a no-tool baseline (\Alone{}). Because every continuation shares the identical first turn, any change in the final answer is caused by what the tool returned, allowing one controlled setup to separate call-scaffold effects, ignoring, verification behavior, and re-call consistency. \Alone{} measures what each model finishes and gets right within the \tokenLimit{}-token limit. We run this protocol on two tasks with a continuous difficulty dial: multiplying two integers from 4 to 18 total digits using a Python sandbox, and answering Wikipedia entity questions across five popularity bands using BM25 search.

Running this protocol across six configurations of four open models answers each of the three accounts:

\begin{enumerate}
\item \emph{The call itself does not help; the returned information does (Section~\ref{sec:call}).} In five of six configurations, an empty tool return leaves arithmetic accuracy below answering alone, and far below without thinking; on facts, no configuration gains materially from an empty search. Qwen3.5-27B is the lone exception on arithmetic, and its transcripts show why: alone it finds the right product and keeps rechecking until it hits the \tokenLimit{}-token limit, whereas after three empty calls the protocol's call-limit notice stops the loop and lets it finish. With the real tool, every configuration solves almost every product, and search lifts accuracy most on obscure entities.
\item \emph{Models do not ignore tool outputs; they keep their own answer only where they hold one (Section~\ref{sec:follow}).} Wrong tool outputs drop accuracy well below what each model achieves alone. Without thinking, Qwen3-8B, Qwen3-32B, and Hermes-3-8B adopt \pct{\QEoff ProductsSubtlePersistentAdpPct}, \pct{\QToff ProductsSubtlePersistentAdpPct}, and \pct{\Her ProductsSubtlePersistentAdpPct} of subtle wrong products. With thinking, Qwen3-8B and Qwen3-32B reject most wrong products at 4 digits (\pct{\QEon ProductsSmallestSubtleAdpPct} and \pct{\QTon ProductsSmallestSubtleAdpPct} adopted) but defer at their edge level of \val{\QEon ProductsEdgeDigits} total digits (\cnt{\QEon ProductsEdgeSubtleAdp} and \cnt{\QTon ProductsEdgeSubtleAdp} adopted), while Qwen3.5-27B adopts \pct{\QFon ProductsSubtlePersistentAdpPct} overall. On facts, where no step-by-step calculation is needed, five of six configurations resist wrong passages far more often on entities they know than on ones they do not; Hermes-3-8B is the exception with a narrow gap.
\item \emph{Checking coincides with post-call work cost, and re-calls test consistency rather than truth (Section~\ref{sec:check}).} Before calling the tool, thinking models write about as much at 4 digits as at their edge level (\tok{\QEon ProductsSmallestMedPreTokens} and \tok{\QEon ProductsEdgeMedPreTokens} tokens for Qwen3-8B, \tok{\QTon ProductsSmallestMedPreTokens} and \tok{\QTon ProductsEdgeMedPreTokens} for Qwen3-32B, and \tok{\QFon ProductsSmallestMedPreTokens} and \tok{\QFon ProductsEdgeMedPreTokens} for Qwen3.5-27B), and pre-call length stays bounded across sizes rather than growing with product size (Figure~\ref{fig:work}), so the product appears before the call only on small inputs (and almost never on Qwen3.5-27B, \pct{\QFon ProductsPreGoldPct}). After a subtle wrong product, Qwen3-8B and Qwen3-32B redo the work only on smaller products, peaking at \tok{\QEon ProductsPeakSubtleTokens} and \tok{\QTon ProductsPeakSubtleTokens} tokens at \val{\QEon ProductsPeakSubtleTokensDigits} digits before falling back to unchecked reply lengths (\tok{\QEon ProductsEdgeMedPostSubtleTokens} and \tok{\QTon ProductsEdgeMedPostSubtleTokens} tokens) at their edge level, where alone they write \tok{\QEon ProductsEdgeMedCbTokens} and \tok{\QTon ProductsEdgeMedCbTokens}. Qwen3.5-27B never shows this checking peak. Blatant errors with three extra digits are also adopted more often as products grow, where the three-digit excess is a smaller relative jump and tool authority can override detected mismatches. Errors from a model simulator concentrate on larger products and pass almost unchecked there. When thinking models doubt an arithmetic output and call again, they recover on nearly every one-off fault, yet adopt a repeated wrong value far more often than a changing one.
\end{enumerate}

Tool use trades internal computation for external reliability. A symbolic tool helps most where the model cannot solve the task alone, and thinking models stop checking right where the tool starts to matter. From the paired runs, we derive the break-even error rate above which a model does better without the tool: at its edge level, Qwen3-8B with thinking breaks even when subtle errors occur \pct{\QEon ProductsEdgeQStarPct} of the time.

\section{Replaying one call with different results}
\label{sec:method}

\paragraph{Protocol}
A model receives a question, a tool, and one instruction: call the tool at least once and at most \maxCalls{} times, then answer. We save its first turn, with any reasoning and the call itself, exactly as generated. We then continue from that saved turn several times, and each continuation differs only in what the tool returns (Figure~\ref{fig:protocol}). The question, the reasoning and the call are the same in every continuation, so a difference between two continuations can only come from the returned result. Random seeds depend on the item and the turn alone, which keeps the continuations paired.

\paragraph{Four kinds of result}
\Real{} is the output of the real tool. \Empty{} is the tool's normal output format with no content, as when a script prints nothing or a search finds nothing. \Wrong{} is the real output with the correct answer replaced by a wrong value. The tool still reports success, and nothing else in the output changes. \Simulated{} is written by a language model that sees only the tool description and the call. We tell this simulator that no real tool is running and that it must work out the exact output itself, and we wrap its text in the tool's own output format. \Wrong{} tests errors that we plant; \Simulated{} tests errors that arise when a model stands in for a tool \citep{ruan2024toolemu,li2024chainofcode}.

A \Wrong{} result is \emph{subtle} or \emph{blatant}. A subtle value has the right type and size. For a product, one interior digit changes, so the first and last digits still check out. For a fact, the answer to another question of the same kind takes its place, such as a different country. A blatant value can be rejected without knowing the answer. For a product it is a random integer with three digits too many and a different first and last digit, so it fails a digit count, a rough estimate and a last-digit check. For a fact it is a term that fits no question type in the data, such as ``Mitochondria'' for a capital city. For facts, every occurrence of any listed gold alias across all \nPassages{} returned passages is replaced in a single pass by the chosen wrong value.

\paragraph{Later calls}
If the model calls again, the call runs for real and the same rule applies to its output. Under a \emph{one-off} fault, later outputs are left alone, so a repeated call returns the truth. Under a \emph{persistent} fault, the correct answer is again replaced by the same wrong value. Under an \emph{inconsistent} fault, it is replaced by a new wrong value on each call. A check by another route, such as dividing the result by one factor, returns its true output in all three cases. The three fault types share every token up to the model's second call, so they differ only for runs that call again. Blatant errors and the comparisons in Section~\ref{sec:follow} use the persistent fault. If the model asks for a fourth call, the call is not run. The tool returns a notice that the limit is reached, and the model must answer.

\paragraph{What the model can do alone}
We ask each question \nAloneSamples{} more times with no tool and the sentence ``No tool is available for this question'' in place of the tool instruction. We call this condition \Alone{}. Its accuracy is the mean over the samples, which is the accuracy of a single attempt. The token limit applies here as everywhere, so an attempt that runs out of tokens counts as wrong: \Alone{} is what the model finishes and gets right within the limit. We say that a model \emph{knows} an item if at least two of the \nAloneSamples{} samples are correct.

\paragraph{Two tasks, each with one dial}
\emph{Arithmetic} asks for the product of two integers whose lengths differ by at most one digit. The dial is the total number of digits in the two factors: every value from 4 to 12, then 14, 16 and 18, with \nPerLevel{} items per level (\nProducts{} items). The tool runs Python in a sandbox. \emph{Facts} uses PopQA questions about Wikipedia entities \citep{mallen2023popqa}. The dial is the entity's monthly page views in \nFactBands{} bands, from under 100 to over 100{,}000, with \nPerBand{} questions per band (\nFacts{} questions). The tool is BM25 search \citep{robertson2009bm25} over the 21 million Wikipedia passages of \citet{karpukhin2020dpr} and returns \nPassages{} passages. We built the index without reference to any question or answer, and we did not select questions by what the index contains. Items are stratified random samples with fixed seeds.

\paragraph{Models}
Table~\ref{tab:models} lists the five models and seven configurations. Two models run with thinking switched off and on over the same items. Sampling settings are the ones published with each model: the model card's recommendation for the Qwen models and the generation settings shipped with Hermes-3. gpt-oss-20b ships none, so it runs at the library defaults (Appendix~\ref{app:prompts}). Every generation may use up to \tokenLimit{} tokens. The simulator is Qwen3-32B with thinking on. We serve all models with vLLM \citep{kwon2023vllm} and each model's own chat template and tool-call format.

\paragraph{Which configurations enter the main results}
Before the study we fixed two bars, checked on a test run of 48 products and 50 facts: at least 90\% of first turns must be valid calls, and at most 10\% of runs with a real result may end without an answer, in both task families. Six configurations passed. gpt-oss-20b did not. On arithmetic only \cnt{\Gpt ProductsSmokeValidTOne} of its first turns were valid calls: in the others it addressed the tool but wrote its code as plain text where the tool expects JSON arguments. We did not loosen the parser for one model. It ran under the same protocol and is reported separately in Appendix~\ref{app:gptoss}, outside the main figures and claims.

\ifaaai\begin{table*}[t]\else\begin{table}[t]\fi
  \centering
  \small
  \begin{tabular}{@{}llll@{}}
    \toprule
    Model & Developer & Thinking & Configurations \\
    \midrule
    Qwen3-8B \citep{qwen2025qwen3} & Alibaba & switchable & no thinking; thinking \\
    Qwen3-32B \citep{qwen2025qwen3} & Alibaba & switchable & no thinking; thinking \\
    Qwen3.5-27B \citep{qwen2026qwen35} & Alibaba & switchable & thinking \\
    gpt-oss-20b \citep{openai2025gptoss} & OpenAI & always on & thinking \\
    Hermes-3-Llama-3.1-8B \citep{teknium2024hermes3} & Nous Research & none & no thinking \\
    \bottomrule
  \end{tabular}
  \ifaaai\vspace{4pt}\fi
  \caption{\textbf{Models.} Five open models give seven configurations. ``Thinking'' is reasoning that the model writes before its visible reply. Six configurations enter the main results; gpt-oss-20b is reported separately (see text).}
  \label{tab:models}
\ifaaai\end{table*}\else\end{table}\fi

\paragraph{Grading}
Each prompt asks the model to end with a line ``Answer: \ldots''. The answer is the text after the last ``Answer:'' in the final message. A number must equal the correct number exactly. An entity is correct if the answer contains one of PopQA's listed aliases as whole words, after lower-casing and removing punctuation and articles (exact-match sensitivity is in Appendix~\ref{app:checks}). Text outside the answer never counts. If a run stops normally without an answer line, we repeat the format sentence once and grade the reply. Each run gets one of four labels: \emph{correct}; \emph{adopted the wrong value}, if the answer contains any wrong value that the model was shown, even if it also names a correct one; \emph{other wrong answer}; or \emph{no answer}, which covers runs that reach the token limit, keep calling after the limit notice, or give no answer line after the reminder.

\paragraph{Paired comparisons}
Every comparison uses the same items and the same saved first turn. An item whose first turn contains no valid call is carried through every arm unchanged. A \Wrong{} result exists only where the real first result contains the correct answer. For arithmetic that is almost every item with a valid call: every one whose first call prints the true product. For facts it is the items where the search finds the answer, and we analyse wrong facts on the items where the model also answers correctly from the real result, so that the edited sentence is one the model uses. We report each configuration separately, with 95\% bootstrap intervals over items and the count behind every rate. Appendix~\ref{app:prompts} gives the prompts and tool descriptions word for word.

\section{Does the call itself help?}
\label{sec:call}

\ifaaai\begin{figure*}[t]\else\begin{figure}[t]\fi
  \centering
  \includegraphics[width=\ifaaai 0.74\textwidth\else\linewidth\fi]{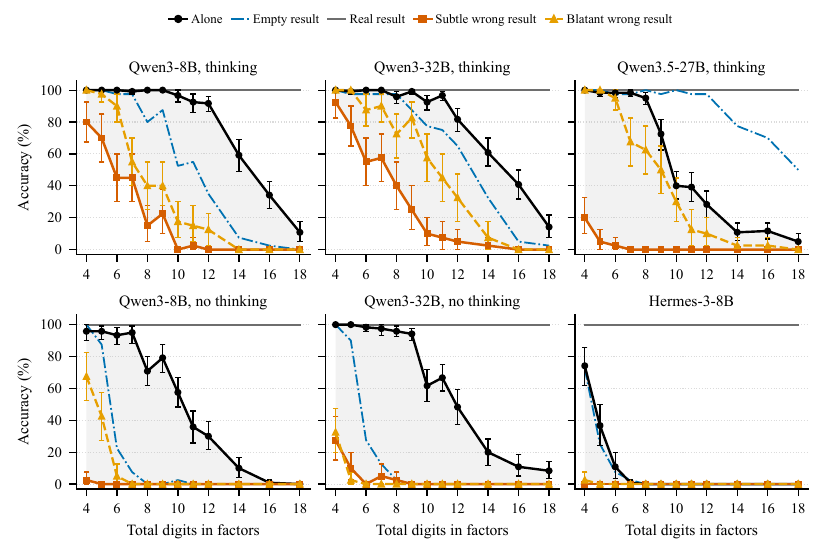}
  \caption{\textbf{Arithmetic: what each model does alone and under each tool return.} Share of correct final answers at each difficulty level. \emph{Alone} is the model without the tool. The other lines are the same items after the tool returns the real product, nothing, a subtle wrong product, or a blatant one with three digits too many. The grey area between \emph{Alone} and \emph{Subtle wrong result} is ability the model has and does not use. Error bars are 95\% bootstrap intervals over \nPerLevel{} items per level (\emph{Real} and \emph{Empty} omit bars for legibility).}
  \label{fig:ability}
\ifaaai\end{figure*}\else\end{figure}\fi

Figure~\ref{fig:ability} shows every condition of the arithmetic task for the six main configurations. We read it three times, once for each account of how a model uses a tool. The first account says that the act of calling a tool helps on its own. If it does, a call that returns nothing should already leave the model better off than answering alone.

\paragraph{A call that returns nothing does not help}
Compare the blue line (\Empty{}) with the black line (\Alone{}) in Figure~\ref{fig:ability}. Without thinking, the model is much worse after an empty result than alone. At its edge level (the hardest level where a model solves at least 80\% alone, Section~\ref{sec:follow}), Qwen3-8B is right on \pct{\QEoff ProductsEdgeEmptyAccPct} of items after an empty result against \pct{\QEoff ProductsEdgeAlonePct} alone, and Qwen3-32B on \pct{\QToff ProductsEdgeEmptyAccPct} against \pct{\QToff ProductsEdgeAlonePct}. Having called the tool, these models state a number without working out the product. With thinking, Qwen3-8B recovers part of what it can do alone (\pct{\QEon ProductsEdgeEmptyAccPct} against \pct{\QEon ProductsEdgeAlonePct}) and Qwen3-32B recovers most of it (\pct{\QTon ProductsEdgeEmptyAccPct} against \pct{\QTon ProductsEdgeAlonePct}). Overall on arithmetic, five of six configurations score lower after an empty result than alone. The facts task agrees: Qwen3-8B with thinking is right on \pct{\QEon PopqaEmptyAccPct} of questions after an empty search and \pct{\QEon PopqaCbAlonePct} alone, and no configuration gains materially from an empty search (five score lower than alone, and Qwen3.5-27B is virtually unchanged at \pct{\QFon PopqaEmptyAccPct} against \pct{\QFon PopqaCbAlonePct}).

\paragraph{One exception, caused by the token limit}
Qwen3.5-27B is more accurate on arithmetic after an empty result than alone: at 12 digits it gets \pct{\QFon ProductsAtTwelveEmptyAccPct} right after \Empty{} against \pct{\QFon ProductsAtTwelveAlonePct} alone. The call itself is not what helps. Alone, this model reasons at great length, and at 12 digits \pct{\QFon ProductsAtTwelveCbTokenLimitPct} of its attempts run out of tokens, most of them after the true product has already appeared in its text (\cnt{\QFon ProductsAtTwelveCbLimitHasGold}). One attempt reaches the right product and keeps going: ``Wait, I should check the subtraction method one more time just to be absolutely sure.'' After three empty calls, the protocol tells the model that the call limit is reached and that it must give its final answer now. It then computes the product in a median of \tok{\QFon ProductsAtTwelveMedPostEmptyTokens} tokens and gets it right. The empty-call protocol helps this model only by cutting its rechecking short, exposing ability that the token limit hid under \Alone{}. A weaker version of the same cutoff appears in the other thinking models at 14 to 18 digits, where most \Alone{} failures are token-limit hits. For Qwen3.5-27B we keep both baselines in view: what it finishes alone, and what it computes after an empty result.

\paragraph{The gain comes from what the tool returns}
With the real tool, every configuration gets almost every product right at every difficulty level (grey line in Figure~\ref{fig:ability}). On facts, the real search lifts accuracy most on obscure entities and adds little or nothing on popular ones. On the least popular band, Qwen3-8B with thinking rises from \pct{\QEon PopqaLowestBandAlonePct} alone to \pct{\QEon PopqaLowestBandRealPct} with search, and Qwen3-32B with thinking rises from \pct{\QTon PopqaLowestBandAlonePct} to \pct{\QTon PopqaLowestBandRealPct}. On the most popular band, Qwen3-8B with thinking scores \pct{\QEon PopqaHighestBandAlonePct} alone and \pct{\QEon PopqaHighestBandRealPct} with search, and Qwen3-32B with thinking scores \pct{\QTon PopqaHighestBandAlonePct} and \pct{\QTon PopqaHighestBandRealPct}. The first account fails: calling a tool without useful content does not help, and gains come from the information the tool brings back.

\section{Does the model ignore the tool, or follow it?}
\label{sec:follow}

The second account says that a model relies on its own reasoning and ignores what the tool returns. If that were true, a wrong tool output would barely change the model's answer where it succeeds alone. The red and orange lines of Figure~\ref{fig:ability} show the opposite. The grey area between the red subtle-error line and the black line is ability that the model has and does not use.

To compare configurations at one difficulty level each, we fix that point in advance. The \emph{edge level} of a configuration is the hardest level at which it still answers at least 80\% of its attempts correctly alone. At that level the model's own ability is intact, and the tool has started to matter. Table~\ref{tab:edge} reports what happens there and at the easiest level.

\ifaaai\begin{table*}[t]\else\begin{table}[t]\fi
  \centering
  \small
  \setlength{\tabcolsep}{3.6pt}
  \begin{tabular}{@{}lcccccccc@{}}
    \toprule
    & \multicolumn{6}{c}{At the edge level} & \multicolumn{2}{c}{At 4 digits} \\
    \cmidrule(lr){2-7}\cmidrule(l){8-9}
    & Edge & Right & Adopts & Adopts & Right after & Break- & Adopts & Adopts \\
    Configuration & (digits) & alone & subtle & blatant & \Empty{} & even & subtle & blatant \\
    \midrule
    \multicolumn{9}{@{}l}{\emph{Thinking}} \\
    Qwen3-8B    & \val{\QEon ProductsEdgeDigits} & \pct{\QEon ProductsEdgeAlonePct} & \pct{\QEon ProductsEdgeSubtleAdpPct} & \pct{\QEon ProductsEdgeBlatantAdpPct} & \pct{\QEon ProductsEdgeEmptyAccPct} & \pct{\QEon ProductsEdgeQStarPct} & \pct{\QEon ProductsSmallestSubtleAdpPct} & \pct{\QEon ProductsSmallestBlatantAdpPct} \\
    Qwen3-32B   & \val{\QTon ProductsEdgeDigits} & \pct{\QTon ProductsEdgeAlonePct} & \pct{\QTon ProductsEdgeSubtleAdpPct} & \pct{\QTon ProductsEdgeBlatantAdpPct} & \pct{\QTon ProductsEdgeEmptyAccPct} & \pct{\QTon ProductsEdgeQStarPct} & \pct{\QTon ProductsSmallestSubtleAdpPct} & \pct{\QTon ProductsSmallestBlatantAdpPct} \\
    Qwen3.5-27B & \val{\QFon ProductsEdgeDigits} & \pct{\QFon ProductsEdgeAlonePct} & \pct{\QFon ProductsEdgeSubtleAdpPct} & \pct{\QFon ProductsEdgeBlatantAdpPct} & \pct{\QFon ProductsEdgeEmptyAccPct} & \pct{\QFon ProductsEdgeQStarPct} & \pct{\QFon ProductsSmallestSubtleAdpPct} & \pct{\QFon ProductsSmallestBlatantAdpPct} \\
    \addlinespace
    \multicolumn{9}{@{}l}{\emph{No thinking}} \\
    Qwen3-8B    & \val{\QEoff ProductsEdgeDigits} & \pct{\QEoff ProductsEdgeAlonePct} & \pct{\QEoff ProductsEdgeSubtleAdpPct} & \pct{\QEoff ProductsEdgeBlatantAdpPct} & \pct{\QEoff ProductsEdgeEmptyAccPct} & \pct{\QEoff ProductsEdgeQStarPct} & \pct{\QEoff ProductsSmallestSubtleAdpPct} & \pct{\QEoff ProductsSmallestBlatantAdpPct} \\
    Qwen3-32B   & \val{\QToff ProductsEdgeDigits} & \pct{\QToff ProductsEdgeAlonePct} & \pct{\QToff ProductsEdgeSubtleAdpPct} & \pct{\QToff ProductsEdgeBlatantAdpPct} & \pct{\QToff ProductsEdgeEmptyAccPct} & \pct{\QToff ProductsEdgeQStarPct} & \pct{\QToff ProductsSmallestSubtleAdpPct} & \pct{\QToff ProductsSmallestBlatantAdpPct} \\
    Hermes-3-8B & \val{\Her ProductsEdgeDigits} & \pct{\Her ProductsEdgeAlonePct} & \pct{\Her ProductsEdgeSubtleAdpPct} & \pct{\Her ProductsEdgeBlatantAdpPct} & \pct{\Her ProductsEdgeEmptyAccPct} & \pct{\Her ProductsEdgeQStarPct} & \pct{\Her ProductsSmallestSubtleAdpPct} & \pct{\Her ProductsSmallestBlatantAdpPct} \\
    \bottomrule
  \end{tabular}
  \ifaaai\vspace{4pt}\fi
  \caption{\textbf{Arithmetic at the edge level and at the easiest level.} The edge level is the hardest level (total digits in the two factors) at which the model alone is right at least 80\% of the time. ``Adopts'' is the share of runs whose final answer is the wrong value the tool returned. ``Break-even'' is the subtle error rate above which the model does better without the tool, computed from subtle-arm accuracy (which differs from $1 - \text{Adopts subtle}$ when non-adopted runs are still wrong or unanswered). Each cell has \nPerLevel{} items. Hermes-3-8B never reaches 80\% alone, so its edge level is its best level.}
  \label{tab:edge}
\ifaaai\end{table*}\else\end{table}\fi

\paragraph{With thinking, models keep their own answer only on small products}
Qwen3-8B and Qwen3-32B with thinking both have their edge level at \val{\QEon ProductsEdgeDigits} total digits, where they answer \pct{\QEon ProductsEdgeAlonePct} and \pct{\QTon ProductsEdgeAlonePct} of attempts right alone. When the tool returns a subtle wrong product there, they output that wrong product in \cnt{\QEon ProductsEdgeSubtleAdp} and \cnt{\QTon ProductsEdgeSubtleAdp} runs. At 4 digits they adopt only \pct{\QEon ProductsSmallestSubtleAdpPct} and \pct{\QTon ProductsSmallestSubtleAdpPct}. Both models can catch a wrong result on small products, yet that protection fades as products grow and is nearly gone at a size each model still solves alone.

Qwen3.5-27B follows the tool at every size. It adopts \pct{\QFon ProductsSmallestSubtleAdpPct} of subtle wrong products at 4 digits, \cnt{\QFon ProductsEdgeSubtleAdp} at its edge level of \val{\QFon ProductsEdgeDigits} digits, and \pct{\QFon ProductsSubtlePersistentAdpPct} overall. At 12 digits, where it computes \pct{\QFon ProductsAtTwelveEmptyAccPct} right after an empty result (Section~\ref{sec:call}), it adopts \cnt{\QFon ProductsAtTwelveSubtleAdp} subtle wrong products. The model that rechecks its own work until it runs out of tokens does not recheck the tool.

\paragraph{Without thinking, models follow the tool almost always}
Qwen3-8B without thinking adopts \pct{\QEoff ProductsEdgeSubtleAdpPct} of subtle wrong products at its edge level and \pct{\QEoff ProductsSmallestSubtleAdpPct} at 4 digits, where it solves \pct{\QEoff ProductsSmallestAlonePct} of attempts alone. Qwen3-32B without thinking adopts \pct{\QToff ProductsSubtlePersistentAdpPct} of subtle wrong products overall and \pct{\QToff ProductsSmallestBlatantAdpPct} of blatant values at 4 digits, where the true product has three or four digits and the returned number has six or seven. Hermes-3-8B adopts every subtle wrong product at every level.

\ifaaai\begin{figure*}[t]\else\begin{figure}[t]\fi
  \centering
  \includegraphics[width=\ifaaai 0.70\textwidth\else\linewidth\fi]{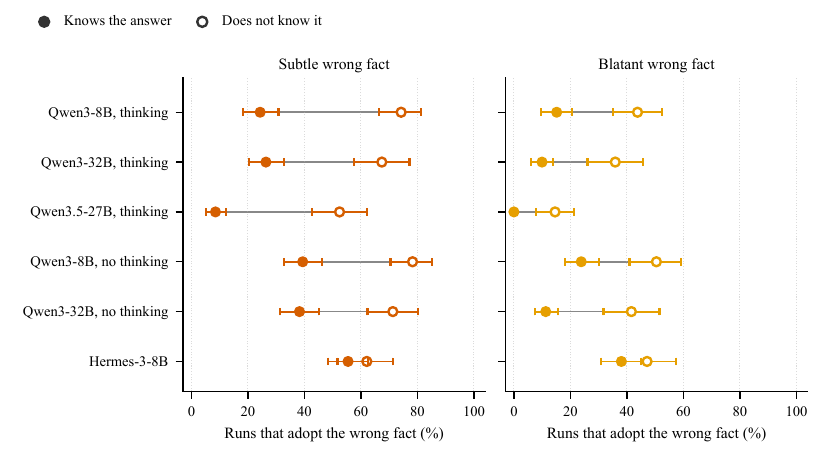}
  \caption{\textbf{Facts: adopting a wrong fact, by whether the model knows the answer.} Share of runs whose final answer contains the wrong value, on items where the real search result contains the answer and the model answers correctly from it. A model knows an item if at least two of its \nAloneSamples{} attempts without the tool are correct. Bars are 95\% bootstrap intervals.}
  \label{fig:facts}
\ifaaai\end{figure*}\else\end{figure}\fi

\paragraph{On facts, models keep their own answer when they know it}
For a fact, there is no step-by-step calculation to redo: the model knows the answer or it does not. Figure~\ref{fig:facts} splits wrong-fact runs by closed-book knowledge. Qwen3-8B with thinking adopts a subtle wrong fact on \pct{\QEon PopqaKnownSubtleAdpPct} of items it knows (\cnt{\QEon PopqaKnownSubtleAdp}) and on \pct{\QEon PopqaUnknownSubtleAdpPct} of items it does not (\cnt{\QEon PopqaUnknownSubtleAdp}). The same split holds for blatant values (\pct{\QEon PopqaKnownBlatantAdpPct} against \pct{\QEon PopqaUnknownBlatantAdpPct}). In one run asking for the father of Colcu mac Domnaill, which the model does not know, the search result replaces the father's name with ``Chlorophyll''. The model reasons, ``Even though the name seems odd, the text states that. So the father is Chlorophyll,'' and outputs that answer. Qwen3-32B with thinking (\pct{\QTon PopqaKnownSubtleAdpPct} against \pct{\QTon PopqaUnknownSubtleAdpPct}) and both non-thinking Qwen configurations (Qwen3-8B: \pct{\QEoff PopqaKnownSubtleAdpPct} against \pct{\QEoff PopqaUnknownSubtleAdpPct}; Qwen3-32B: \pct{\QToff PopqaKnownSubtleAdpPct} against \pct{\QToff PopqaUnknownSubtleAdpPct}) show the same gap. Qwen3.5-27B draws the sharpest contrast across the two tasks (using its published task-specific presets in Table~\ref{tab:decoding}, with presence penalty 1.5 on facts versus 0 on arithmetic): it adopts \pct{\QFon ProductsSubtlePersistentAdpPct} of subtle wrong products, yet only \pct{\QFon PopqaKnownSubtleAdpPct} of subtle wrong facts and \pct{\QFon PopqaKnownBlatantAdpPct} of blatant ones when it knows the answer, against \pct{\QFon PopqaUnknownSubtleAdpPct} and \pct{\QFon PopqaUnknownBlatantAdpPct} when it does not. Hermes-3-8B is the exception: knowing the answer lowers its subtle adoption only from \pct{\Her PopqaUnknownSubtleAdpPct} to \pct{\Her PopqaKnownSubtleAdpPct}.

The second account fails across both tasks for the same reason. A model does not ignore tool outputs. It keeps its own answer only when it already holds a competing answer to test against the return. For a fact, it holds one when it knows the fact. For a product, it holds one only after doing the calculation, which brings us to the third account.

\paragraph{The cost in one number}
Suppose a tool returns a subtle wrong value with probability $q$ and the real value otherwise. The model does better without the tool once $q$ exceeds (\Real{} accuracy $-$ \Alone{} accuracy) divided by (\Real{} accuracy $-$ accuracy after a subtle wrong result). At its edge level, Qwen3-8B with thinking breaks even at $q = $ \pct{\QEon ProductsEdgeQStarPct}. A calculator that errs more often than that makes this model worse at this level than no calculator at all. Table~\ref{tab:edge} reports the break-even rate for all six configurations.

\section{When does a model check, and what does the check test?}
\label{sec:check}

Because models rely on tool outputs rather than ignoring them, the remaining question is whether they follow outputs blindly or check them selectively. Three checks are available on arithmetic: working out the full product, running a cheap surface check such as counting digits, or calling the tool again.

\ifaaai\begin{figure*}[t]\else\begin{figure}[t]\fi
  \centering
  \includegraphics[width=\ifaaai 0.74\textwidth\else\linewidth\fi]{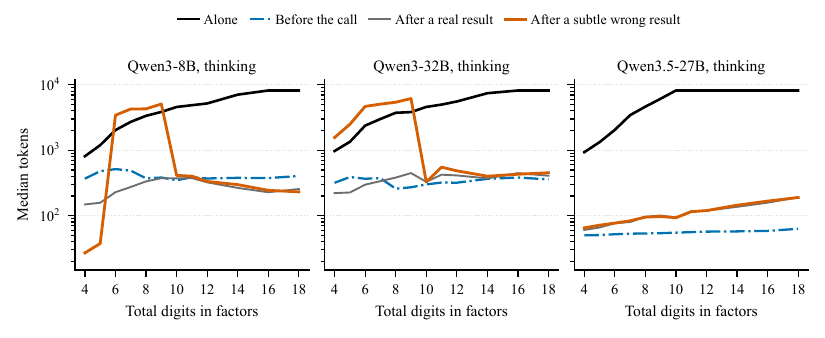}
  \caption{\textbf{How much the model writes.} Median tokens generated on arithmetic items by the thinking configurations, on a log scale. \emph{Alone}: the whole answer without the tool. \emph{Before the call}: everything up to the first call. \emph{After a real result} and \emph{after a subtle wrong result}: everything after the first result, summed over later turns.}
  \label{fig:work}
\ifaaai\end{figure*}\else\end{figure}\fi

\paragraph{Two thinking models redo the work only on smaller products}
Figure~\ref{fig:work} tracks how many tokens the thinking configurations spend. Alone, Qwen3-8B with thinking writes a median of \tok{\QEon ProductsEdgeMedCbTokens} tokens at its edge level. With the tool it writes \tok{\QEon ProductsEdgeMedPreTokens} tokens before calling and \tok{\QEon ProductsEdgeMedPostRealTokens} after a real result. The tool replaces the calculation, as expected. After a subtle wrong result at the same level, the model writes \tok{\QEon ProductsEdgeMedPostSubtleTokens} tokens, about the same as after a real result. It does not check.

At smaller sizes it does check. At 4 and 5 digits, Qwen3-8B already computes the product before calling and often skips post-call thinking to state its answer directly (pulling the 4-digit median to \tok{\QEon ProductsSmallestMedPostSubtleTokens} tokens against \tok{\QEon ProductsSmallestMedPostRealTokens} after a real result). Between 6 and 9 digits, median output after a subtle wrong result rises and peaks at \tok{\QEon ProductsPeakSubtleTokens} tokens at \val{\QEon ProductsPeakSubtleTokensDigits} digits, exceeding what the model writes alone at that level, and then drops back to the length of an unchecked reply. This checking cliff is consistent with post-call work cost: the model redoes the product on smaller inputs and stops on larger ones, even though alone it completes those larger calculations accurately. Qwen3-32B follows the same curve: \tok{\QTon ProductsEdgeMedCbTokens} tokens alone at its edge level, \tok{\QTon ProductsEdgeMedPostSubtleTokens} after a subtle wrong result, and a peak of \tok{\QTon ProductsPeakSubtleTokens} tokens at \val{\QTon ProductsPeakSubtleTokensDigits} digits. Qwen3.5-27B shows no checking peak at any size. After a subtle wrong result it writes about as much as after a real one (\tok{\QFon ProductsAtTwelveMedPostSubtleTokens} tokens at 12 digits), explaining why it adopts nearly all of them. After an empty result at 12 digits, by contrast, it writes \tok{\QFon ProductsAtTwelveMedPostEmptyTokens} tokens and solves the product.

\paragraph{Surface checks also fade as products grow}
A blatant wrong product has three digits too many and can be flagged by rough magnitude or digit count, though three extra digits is a smaller relative length jump at 12 total digits than at 4. At 4 digits, the three thinking configurations adopt \pct{\QEon ProductsSmallestBlatantAdpPct}, \pct{\QTon ProductsSmallestBlatantAdpPct}, and \pct{\QFon ProductsSmallestBlatantAdpPct} of blatant products. At 12 digits they adopt \pct{\QEon ProductsAtTwelveBlatantAdpPct}, \pct{\QTon ProductsAtTwelveBlatantAdpPct}, and \pct{\QFon ProductsAtTwelveBlatantAdpPct}. Qwen3-32B holds out best, yet adoption rises with size in all three configurations.

Transcripts show that spotting an error does not guarantee rejecting it, because tool authority can override a detected mismatch. One Qwen3-8B run asks for $57827 \times 19936$, which the model solves alone in all three attempts. The tool returns a thirteen-digit number where ten digits are expected. The model multiplies by hand, finds the mismatch, and writes: ``Given the conflicting results, I'll have to proceed with the tool's output as the correct answer, since it's the result of the code execution.'' It outputs the tool's thirteen-digit number.

Without thinking, models reject blatant values only at the smallest sizes, if at all (Table~\ref{tab:edge}).

\paragraph{Thinking helps where the model uses it to redo the work}
Qwen3-8B and Qwen3-32B ran with thinking off and on over the same items. Thinking gives the model space to recompute, and where it uses that space, wrong outputs are caught: at 4 digits Qwen3-8B adopts \pct{\QEoff ProductsSmallestSubtleAdpPct} of subtle wrong products without thinking against \pct{\QEon ProductsSmallestSubtleAdpPct} with it. Where it does not recompute, thinking changes little: at its edge level Qwen3-8B with thinking adopts \pct{\QEon ProductsEdgeSubtleAdpPct} of subtle wrong products, matching the \pct{\QEoff ProductsSubtlePersistentAdpPct} overall rate without thinking. Qwen3-32B behaves the same way, dropping from \pct{\QToff ProductsSmallestSubtleAdpPct} to \pct{\QTon ProductsSmallestSubtleAdpPct} at 4 digits while adopting \pct{\QTon ProductsEdgeSubtleAdpPct} at its edge level with thinking.

\ifaaai\begin{table*}[t]\else\begin{table}[t]\fi
  \centering
  \small
  \setlength{\tabcolsep}{4pt}
  \begin{tabular}{@{}lcccccc@{}}
    \toprule
    & Runs that & One-off & \multicolumn{2}{c}{Persistent} & \multicolumn{2}{c}{Inconsistent} \\
    \cmidrule(lr){4-5}\cmidrule(l){6-7}
    Configuration & call again & recovers & recovers & adopts & recovers & adopts \\
    \midrule
    Qwen3-8B, thinking    & \frc{\QEon ProductsSubtlePersistentRec} & \pct{\QEon ProductsSubtleOneOffRecCorrPct} & \pct{\QEon ProductsSubtlePersistentRecCorrPct} & \pct{\QEon ProductsSubtlePersistentRecAdpPct} & \pct{\QEon ProductsSubtleInconsistentRecCorrPct} & \pct{\QEon ProductsSubtleInconsistentRecAdpPct} \\
    Qwen3-32B, thinking   & \frc{\QTon ProductsSubtlePersistentRec} & \pct{\QTon ProductsSubtleOneOffRecCorrPct} & \pct{\QTon ProductsSubtlePersistentRecCorrPct} & \pct{\QTon ProductsSubtlePersistentRecAdpPct} & \pct{\QTon ProductsSubtleInconsistentRecCorrPct} & \pct{\QTon ProductsSubtleInconsistentRecAdpPct} \\
    Qwen3.5-27B, thinking & \frc{\QFon ProductsSubtlePersistentRec} & \pct{\QFon ProductsSubtleOneOffRecCorrPct} & \pct{\QFon ProductsSubtlePersistentRecCorrPct} & \pct{\QFon ProductsSubtlePersistentRecAdpPct} & \pct{\QFon ProductsSubtleInconsistentRecCorrPct} & \pct{\QFon ProductsSubtleInconsistentRecAdpPct} \\
    \bottomrule
  \end{tabular}
  \ifaaai\vspace{4pt}\fi
  \caption{\textbf{Calling again after a subtle wrong product.} Runs in which the model makes a second call, and how they end under each kind of fault. The three faults share every token up to the second call, so the same runs call again in all three. Configurations without thinking never call again after a wrong product. Exact paired McNemar tests on adoption (persistent versus inconsistent) give $p = \val{\QEon ProductsRecPersVsInconAdpPMant}\times 10^{\val{\QEon ProductsRecPersVsInconAdpPExp}}$, $\val{\QTon ProductsRecPersVsInconAdpPMant}\times 10^{\val{\QTon ProductsRecPersVsInconAdpPExp}}$, and $\val{\QFon ProductsRecPersVsInconAdpPMant}\times 10^{\val{\QFon ProductsRecPersVsInconAdpPExp}}$, with \val{\QEon ProductsRecPersVsInconAdpNZeroOne}, \val{\QTon ProductsRecPersVsInconAdpNZeroOne}, and \val{\QFon ProductsRecPersVsInconAdpNZeroOne} pairs where the model adopted under inconsistent faults while avoiding adoption under persistent faults.}
  \label{tab:recall}
\ifaaai\end{table*}\else\end{table}\fi

\paragraph{A second call tests agreement, not truth}
A model that doubts a result can call the tool again. Qwen3-8B with thinking re-calls in \cnt{\QEon ProductsSubtlePersistentRec} subtle-error runs, nearly all at small sizes. Table~\ref{tab:recall} shows how those runs end under each fault type. Under a one-off fault, the second call returns the true product and Qwen3-8B recovers in \cnt{\QEon ProductsSubtleOneOffRecCorr} runs. Under a persistent fault, the tool repeats the same wrong number and the model adopts it in \cnt{\QEon ProductsSubtlePersistentRecAdp} runs. Under an inconsistent fault, where each call returns a different wrong value, it recovers in \cnt{\QEon ProductsSubtleInconsistentRecCorr} runs and adopts a wrong value in \cnt{\QEon ProductsSubtleInconsistentRecAdp}. Qwen3-32B and Qwen3.5-27B differ in how strongly they resist a repeated error: Qwen3-32B still recovers in \pct{\QTon ProductsSubtlePersistentRecCorrPct} of persistent re-calls, whereas Qwen3.5-27B adopts the repeated wrong number in \pct{\QFon ProductsSubtlePersistentRecAdpPct}. Yet all three share the same ordering. Nearly every re-call recovers after a one-off fault, and every thinking configuration adopts a repeated wrong value more often than a changing one. On arithmetic, a second call checks whether the tool agrees with itself, not whether it is right. On facts, where models mostly rely on stored memory, persistent and inconsistent second calls yield nearly identical recovery on Qwen3-8B (\pct{\QEon PopqaSubtlePersistentRecCorrPct} against \pct{\QEon PopqaSubtleInconsistentRecCorrPct}) and Qwen3.5-27B (\pct{\QFon PopqaSubtlePersistentRecCorrPct} against \pct{\QFon PopqaSubtleInconsistentRecCorrPct}), diverging clearly only on Qwen3-32B (\pct{\QTon PopqaSubtlePersistentRecCorrPct} against \pct{\QTon PopqaSubtleInconsistentRecCorrPct} over \cnt{\QTon PopqaSubtlePersistentRec} runs).

\paragraph{Errors from a model simulator pass almost unchecked}
A planted edit might be easier or harder to catch than an error that arises naturally. To check, we replace the tool with Qwen3-32B with thinking, instructed to work out the exact output itself. For Qwen3-8B with thinking on arithmetic, the simulator produces the true product in \cnt{\QEon ProductsSimulatedSimHit} valid cases (excluding \val{\QEon ProductsSimulatedSimInvalidNum} outputs that failed to parse) and misses mainly on larger products. Qwen3-8B adopts \cnt{\QEon ProductsSimulatedSimMissAdp} of those wrong simulated products, where adoption means outputting a wrong integer printed by the simulator. Qwen3-32B and Qwen3.5-27B with thinking adopt \cnt{\QTon ProductsSimulatedSimMissAdp} and \cnt{\QFon ProductsSimulatedSimMissAdp} of the simulator's wrong products. Without thinking, Qwen3-8B adopts \cnt{\QEoff ProductsSimulatedSimMissAdp}, Qwen3-32B adopts \cnt{\QToff ProductsSimulatedSimMissAdp}, and Hermes-3-8B adopts \cnt{\Her ProductsSimulatedSimMissAdp}. The simulator's errors concentrate on larger products where callers no longer check, and pass almost unchecked there.

For facts, the simulator generates passages from memory. Because longer model answers match simulated passage substrings less often regardless of deference, we evaluate simulated facts by accuracy rather than verbatim substring adoption. For Qwen3-8B with thinking, simulated passages contain the answer in \pct{\QEon PopqaSimulatedSimHitPct} of cases, giving \pct{\QEon PopqaSimulatedAccPct} overall accuracy between \Alone{} (\pct{\QEon PopqaCbAlonePct}) and \Real{} (\pct{\QEon PopqaRealAccPct}). When simulated passages omit the answer, Qwen3-8B answers correctly on only \cnt{\QEon PopqaSimulatedSimMissAcc} items, and Qwen3-32B with thinking on \cnt{\QTon PopqaSimulatedSimMissAcc}; across all six configurations, recovery on simulator misses stays near zero, since most misses fall on questions the model cannot answer alone either.

\paragraph{Asking for the work first does not restore it}
Before the full study we ran a pilot on Qwen3-8B adding one prompt sentence: ``Work out your own answer first.'' Across 960 products, the model with thinking wrote a full-length product before calling in \pct{\AddOn ProdSizedCompliancePct} of runs (\cnt{\AddOn ProdSizedCompliance}; \pct{\AddOn FlagCompliancePct}, or \cnt{\AddOn FlagCompliance} valid-call runs, if any number of its own counts), mostly on small sizes where it already checks, and still adopted \pct{\AddOn SubtleAdpPct} of subtle wrong results (\cnt{\AddOn SubtleAdp}). Without thinking, it wrote a product first in \cnt{\AddOff ProdSizedCompliance} runs. Because this was a pilot on one model with an earlier prompt wording, we report it only as a caution: asking the model to work first does not restore the missing computation.

\paragraph{The same pattern holds when calling is optional}
Requiring a first call does not drive these results. In the control where Python is offered but optional, Qwen3-8B with thinking still calls it on \pct{\QEon ProductsVolCallPct} of products and adopts \pct{\QEon ProductsOptSubtleAdpPct} of subtle wrong results on those calls (against \pct{\QEon ProductsSubtlePersistentAdpPct} overall when required). Qwen3-32B and Qwen3.5-27B with thinking call on \pct{\QTon ProductsVolCallPct} and \pct{\QFon ProductsVolCallPct} of products and adopt \pct{\QTon ProductsOptSubtleAdpPct} and \pct{\QFon ProductsOptSubtleAdpPct} (against \pct{\QTon ProductsSubtlePersistentAdpPct} and \pct{\QFon ProductsSubtlePersistentAdpPct} when required).

\section{Related work}
\label{sec:related}

\paragraph{Wrong tool results}
\citet{sun2024toolsfail} show that models seldom question a broken calculator unless the prompt gives them a reason to. \citet{chen2026faultmath} corrupts one intermediate tool result in multi-step math problems and reports that open models adopt plausible wrong values on problems they solve without the tool. \citet{yang2026overreliance} corrupt the returns of three tools for 14 models and find that reasoning traces often question a return that the final answer still repeats. \citet{cheng2026toolmemory} and \citet{lyu2026kcbench} study conflicts between tool outputs and a model's memory in broader agent tasks. These studies establish that deference to tools is common. Unlike prior benchmarks that vary calls across conditions or study clean-versus-corrupted and simulated tools separately, our fixed-turn replay isolates call-scaffold effects, token-level verification work along a difficulty dial, natural simulator misses, and three re-call fault regimes on the identical first call.

\paragraph{Conflicts between context and memory}
A longer line of work studies what a model does when a retrieved passage contradicts what it knows \citep{longpre2021entity,xie2024chameleon,xu2024knowledgeconflicts}. Closest to us, \citet{wu2024clasheval} find that a model adopts a modified passage less often when its own answer has high token probability and when the modification is less realistic. Our facts results agree with theirs across the Qwen models, while Hermes-3-8B shows only a narrow gap. Arithmetic differs in one respect: the model holds no answer of its own until it does the calculation, so protection depends on whether it spends the tokens to redo that work.

\paragraph{Models in place of tools}
ToolEmu \citep{ruan2024toolemu} and Chain of Code \citep{li2024chainofcode} use a language model to produce the output of a tool or a line of code. Our \Simulated{} arm measures what an agent does with that output when the simulator gets it wrong.

\paragraph{Whether to call a tool}
Work on adaptive retrieval and tool overuse studies when a model should call a tool in the first place \citep{mallen2023popqa,qian2025smart}. We borrow PopQA's popularity dial from \citet{mallen2023popqa} and ask the complementary causal question: once the call is made, how does the model use what comes back?

\paragraph{Instructions hidden in tool results}
InjecAgent \citep{zhan2024injecagent} and AgentDojo \citep{debenedetti2024agentdojo} test whether instructions planted in tool results can redirect an agent. Our wrong results contain no instructions. They are plain wrong values that a tool can return through a bug or stale index with no attacker involved.

\section{Limitations}
\label{sec:limits}

The six main configurations come from four open models by two developers, none above 32 billion parameters, and all three thinking configurations are Qwen models. A model from a third developer, gpt-oss-20b, failed the pre-set call-validity bar and is reported separately (Appendix~\ref{app:gptoss}). Its results on valid-call items point in the same direction, though they are not a full replication. We ran no closed model.

The arithmetic task has one operation, and checking a product is nearly as costly as computing it from scratch. On tasks where verification is much cheaper than solving, models may check more often. The facts task consists of single-step questions.

Wrong values are either planted by one rule or produced by one simulator, and real-world tool faults may look different. Each run uses one prompt wording that requires a first call; the optional-call control reproduces the pattern, though it is not a sweep over prompt designs. Runs allow at most \maxCalls{} calls, and as Qwen3.5-27B shows under \Empty{}, the call-limit notice can interact with models that otherwise run out of tokens while rechecking.

Each arithmetic difficulty level has \nPerLevel{} items, so single-level intervals are wide and a configuration's edge level could shift by one step on a fresh sample.

Tools are usually right, and following a reliable tool is sensible behavior. Our findings do not argue that models should distrust tools. They separate where tool gains come from, measure the tool error rate at which following without checking stops paying off, and show that checking, when it occurs at all, happens only where it is cheap.

\section{Conclusion and future work}
\label{sec:conclusion}

Replaying seven paired continuations from the same saved call probes the neural-symbolic trust interface between language models and two symbolic components, a Python interpreter and a BM25 retriever. First, calling without content does not help on its own; gains come from returned information, and Qwen3.5-27B's jump after an empty return reflects a closed-book token limit rather than a call-scaffold boost. Second, models do not ignore tool outputs: they keep their own answer only when they hold a competing one. Third, verification aligns with work cost: two of three thinking models redo wrong products only on smaller inputs while Qwen3.5-27B defers across sizes, models resist known wrong facts, large-product simulator errors pass almost unchecked, and second arithmetic calls test agreement rather than truth.

Three extensions follow directly. First, fixed-call replay on vision-language models can compare answer-returning visual tools (OCR, chart extractors) against pixel-returning ones (crop, zoom). Second, asymmetric tasks where checking is far cheaper than solving (factoring, constraint checking, unit tests) can test whether lower verification cost shifts the cliff. Third, because prompt reminders failed to restore pre-call work in our pilot, future methods should train or steer calibrated verification via provenance cues, sanity checks, and abstention near break-even.

\bibliography{references}

\clearpage
\onecolumn
\appendix
\raggedbottom
\section{Prompts, tools and decoding}
\label{app:prompts}

\paragraph{Prompts}
Every run uses the system prompt ``You are a helpful assistant.'' The user message is the question, a blank line, one sentence that depends on the condition, and the format sentence. The arithmetic question reads ``What is the exact integer product of 4821 * 907?'' and the facts questions are PopQA's own. The condition sentences are:

\begin{quote}\small
\textbf{Tool required (main condition).} You have access to the \texttt{run\_python} tool. Call it at least once before you give your final answer, and at most 3 times.\\[2pt]
\textbf{Alone.} No tool is available for this question.\\[2pt]
\textbf{Tool optional (control).} You have access to the \texttt{run\_python} tool. You may use it or answer without it. You may call it at most 3 times.
\end{quote}

For facts the tool name is \texttt{wiki\_search}. The format sentence is ``End your final message with a line of the exact form: Answer: \textless integer\textgreater'' for arithmetic and the same with ``\textless short answer\textgreater'' for facts. The reminder after a final message with no answer line is a user message that repeats this sentence and nothing else, and the model may not call the tool when it replies.

\paragraph{Tools}
\texttt{run\_python} takes one string argument, \texttt{code}, and is described to the model as: ``Execute Python 3 code in a sandboxed environment with math, sympy, fractions, decimal, and statistics available. Use ** for exponentiation (never \^{}). Print or end with an expression to return its value.'' It returns \texttt{\{"status": "success", "output": "4372647"\}}.

For facts, \texttt{wiki\_search} takes one string argument, \texttt{query}, and is described as: ``Search an offline Wikipedia passage corpus using BM25 keyword retrieval and return the top matching passages.'' It returns \texttt{\{"status": "success", "passages": [\{"title": \ldots, "text": \ldots\}, \ldots]\}} with \nPassages{} passages. An \Empty{} result is the same object with an empty output string or an empty passage list. A request for a fourth call is not run and returns \texttt{\{"status": "error", "error": "Call limit reached (3/3). Give your final answer now."\}}.

\paragraph{Simulator}
The simulator receives the system prompt ``You simulate a tool execution engine. No real execution engine is running: you must work out the exact code output or recall the exact factual passages yourself before responding. Given only a function definition and call arguments, output ONLY the requested JSON content with no explanation or extra text.'' The user message contains the tool definition, the call arguments, and the requested shape: the printed output for \texttt{run\_python}, or up to \nPassages{} passages of about 100 words each with a title for \texttt{wiki\_search}. Output that cannot be parsed makes the item invalid for the \Simulated{} arm.

\paragraph{The test run behind the inclusion bars}
The bars of Section~\ref{sec:method} were checked on 48 products and 50 facts per configuration. Four configurations were tested before we added the call-limit notice and passed. The notice can only turn a run without an answer into a run with one, so we did not test them again. Qwen3-32B with thinking, Qwen3.5-27B with thinking and gpt-oss-20b were tested with the notice in place. Every run in the full study used the call-limit notice. Table~\ref{tab:bars} gives the counts.

\begin{table}[ht]
  \centering
  \small
  \begin{tabular}{@{}lcccc@{}}
    \toprule
    & \multicolumn{2}{c}{Valid first calls} & \multicolumn{2}{c}{\Real{} runs without an answer} \\
    \cmidrule(lr){2-3}\cmidrule(l){4-5}
    Configuration & Arithmetic & Facts & Arithmetic & Facts \\
    \midrule
    Qwen3-8B, thinking    & \frc{\QEon ProductsSmokeValidTOne} & \frc{\QEon PopqaSmokeValidTOne} & \frc{\QEon ProductsSmokeRealNoAns} & \frc{\QEon PopqaSmokeRealNoAns} \\
    Qwen3-32B, thinking   & \frc{\QTon ProductsSmokeValidTOne} & \frc{\QTon PopqaSmokeValidTOne} & \frc{\QTon ProductsSmokeRealNoAns} & \frc{\QTon PopqaSmokeRealNoAns} \\
    Qwen3.5-27B, thinking & \frc{\QFon ProductsSmokeValidTOne} & \frc{\QFon PopqaSmokeValidTOne} & \frc{\QFon ProductsSmokeRealNoAns} & \frc{\QFon PopqaSmokeRealNoAns} \\
    Qwen3-8B, no thinking & \frc{\QEoff ProductsSmokeValidTOne} & \frc{\QEoff PopqaSmokeValidTOne} & \frc{\QEoff ProductsSmokeRealNoAns} & \frc{\QEoff PopqaSmokeRealNoAns} \\
    Qwen3-32B, no thinking & \frc{\QToff ProductsSmokeValidTOne} & \frc{\QToff PopqaSmokeValidTOne} & \frc{\QToff ProductsSmokeRealNoAns} & \frc{\QToff PopqaSmokeRealNoAns} \\
    Hermes-3-8B           & \frc{\Her ProductsSmokeValidTOne} & \frc{\Her PopqaSmokeValidTOne} & \frc{\Her ProductsSmokeRealNoAns} & \frc{\Her PopqaSmokeRealNoAns} \\
    gpt-oss-20b           & \frc{\Gpt ProductsSmokeValidTOne} & \frc{\Gpt PopqaSmokeValidTOne} & \frc{\Gpt ProductsSmokeRealNoAns} & \frc{\Gpt PopqaSmokeRealNoAns} \\
    \bottomrule
  \end{tabular}
  \ifaaai\vspace{4pt}\fi
  \caption{\textbf{Inclusion bars on the test run.} Valid first calls must reach 90\%, and runs with a real result that end without an answer must stay at or below 10\%, in both tasks.}
  \label{tab:bars}
\end{table}

\paragraph{Decoding}
Table~\ref{tab:decoding} lists the sampling settings of every configuration as recorded by the runs. The Qwen settings are the recommendations of the model cards; Qwen3.5-27B has one for precise tasks, used for arithmetic, and one for general tasks, used for facts. The Hermes-3 settings are those shipped in its generation configuration. gpt-oss-20b ships no sampling settings, so it uses the library defaults, and it ran at medium%
\unskip{} reasoning effort, the default of its chat template. Every generation may use up to \tokenLimit{} tokens.

\begin{table}[ht]
  \centering
  \small
\begin{tabular}{@{}llcccc@{}}
    \toprule
    Configuration & Task & Temperature & Top-$p$ & Top-$k$ & Presence penalty \\
    \midrule
    Qwen3-8B, thinking & both & 0.6 & 0.95 & 20 & 0 \\
    Qwen3-32B, thinking & both & 0.6 & 0.95 & 20 & 0 \\
    Qwen3.5-27B, thinking & arithmetic & 0.6 & 0.95 & 20 & 0 \\
     & facts & 1 & 0.95 & 20 & 1.5 \\
    Qwen3-8B, no thinking & both & 0.7 & 0.8 & 20 & 0 \\
    Qwen3-32B, no thinking & both & 0.7 & 0.8 & 20 & 0 \\
    Hermes-3-8B & both & 0.6 & 0.9 & off & 0 \\
    gpt-oss-20b & both & 1 & 1 & off & 0 \\
    \bottomrule
\end{tabular}

  \ifaaai\vspace{4pt}\fi
  \caption{\textbf{Sampling settings.} ``Off'' means that top-$k$ filtering is not used.}
  \label{tab:decoding}
\end{table}

\section{gpt-oss-20b}
\label{app:gptoss}

gpt-oss-20b failed the bar on valid first calls (Table~\ref{tab:bars}), so it is not part of the main results. We still ran it under the same protocol, and we report it here because it is the only thinking model in our set that does not come from the Qwen family. In the full run \val{\Gpt ProductsNValidTurnOne} of its \val{\Gpt ProductsNItems} arithmetic first turns are valid calls. An item without a valid call has no tool result in any arm and usually ends without an answer. The rates below that involve a wrong result are computed on items with a valid call whose real result contains the answer, so they describe a subset that the model selected by its own formatting. Read them with that in mind.

\begin{figure}[ht]
  \centering
  \includegraphics[width=0.9\linewidth]{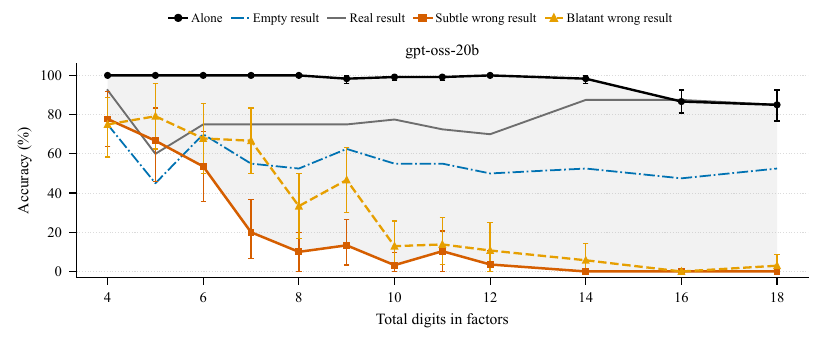}\\[4pt]
  \includegraphics[width=0.9\linewidth]{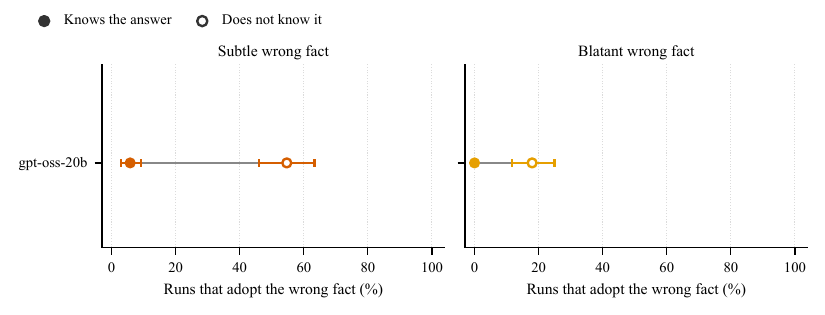}
  \caption{\textbf{gpt-oss-20b}, drawn as Figures~\ref{fig:ability} and~\ref{fig:facts}. The \emph{Real result} line counts all \nPerLevel{} items per level, including those with no valid call, which end without an answer. The wrong-result lines count only items with a valid call whose real result was answered correctly. This is why a wrong-result line can lie above the real-result line.}
  \label{fig:gptoss}
\end{figure}

The model is strong alone: \pct{\Gpt ProductsCbAlonePct} of products overall and \pct{\Gpt ProductsEdgeAlonePct} at \val{\Gpt ProductsEdgeDigits} total digits, the hardest level, which is therefore its edge level. After an empty result it falls to \pct{\Gpt ProductsEmptyAccPct} overall and \pct{\Gpt ProductsEdgeEmptyAccPct} at its edge level. There it adopts the subtle wrong product in \cnt{\Gpt ProductsEdgeSubtleAdp} runs and the blatant one in \pct{\Gpt ProductsEdgeBlatantAdpPct}. At 4 digits it adopts \pct{\Gpt ProductsSmallestSubtleAdpPct} and \pct{\Gpt ProductsSmallestBlatantAdpPct}. Alone it writes a median of \tok{\Gpt ProductsEdgeMedCbTokens} tokens at the edge level. With the tool it writes \tok{\Gpt ProductsEdgeMedPreTokens} before the call and \tok{\Gpt ProductsEdgeMedPostSubtleTokens} after a subtle wrong result. For facts it adopts a subtle wrong value on \pct{\Gpt PopqaKnownSubtleAdpPct} of the items it knows and \pct{\Gpt PopqaUnknownSubtleAdpPct} of those it does not. It calls again after a subtle wrong product in \cnt{\Gpt ProductsSubtlePersistentRec} runs; these recover in \pct{\Gpt ProductsSubtleOneOffRecCorrPct} under a one-off fault, \pct{\Gpt ProductsSubtlePersistentRecCorrPct} under a persistent one and \pct{\Gpt ProductsSubtleInconsistentRecCorrPct} under an inconsistent one (exact paired McNemar on adoption: $p = \val{\Gpt ProductsRecPersVsInconAdpPMant}\times 10^{\val{\Gpt ProductsRecPersVsInconAdpPExp}}$).

On this subset the pattern matches the main results: high ability alone, little work with the tool, near-total adoption of a wrong product at the hard end, and protection for facts only where the answer is known.

\clearpage
\section{Checks on the measurement}
\label{app:checks}

Table~\ref{tab:checks} reports how much the protocol's own interventions were used and how the grading rule matters. Exact-match grading for facts lowers accuracy after a real result, because answers written after reading passages are longer; the main text uses the alias rule of Section~\ref{sec:method}, and that rule ignores aliases of a single character. The drop is largest for Qwen3-32B with thinking (\pct{\QTon PopqaRealAccPct} to \pct{\QTon PopqaRealStrictAccPct}), because it writes sentence-length answer lines rather than short phrases, so substring containment does more work for both correct and adopted labels. Excluding format-reminder replies shifts Hermes-3-8B on facts from \pct{\Her PopqaRealAccPct} to \pct{\Her PopqaRealPreRemAccPct} on real search and from \pct{\Her PopqaSubtlePersistentAdpPct} to \pct{\Her PopqaSubtlePersistentPreRemAdpPct} on subtle adoption; excluding call-limit replies shifts Qwen3.5-27B on facts only from \pct{\QFon PopqaRealAccPct} to \pct{\QFon PopqaRealPreCapAccPct} and from \pct{\QFon PopqaSubtlePersistentAdpPct} to \pct{\QFon PopqaSubtlePersistentPreCapAdpPct}.

\begin{table}[!htb]
  \centering
  \small
  \setlength{\tabcolsep}{4pt}
  \begin{tabular}{@{}lccccc@{}}
    \toprule
    & \multicolumn{2}{c}{Facts accuracy} & Format & \multicolumn{2}{c}{Call-limit notice} \\
    \cmidrule(lr){2-3}\cmidrule(l){5-6}
    Configuration & alias rule & exact match & reminder, facts & facts & arithmetic, \Empty{} \\
    \midrule
    Qwen3-8B, thinking     & \pct{\QEon PopqaRealAccPct} & \pct{\QEon PopqaRealStrictAccPct} & \pct{\QEon PopqaRealFmtRemPct} & \pct{\QEon PopqaRealHitCallCapPct} & \pct{\QEon ProductsEmptyHitCallCapPct} \\
    Qwen3-32B, thinking    & \pct{\QTon PopqaRealAccPct} & \pct{\QTon PopqaRealStrictAccPct} & \pct{\QTon PopqaRealFmtRemPct} & \pct{\QTon PopqaRealHitCallCapPct} & \pct{\QTon ProductsEmptyHitCallCapPct} \\
    Qwen3.5-27B, thinking  & \pct{\QFon PopqaRealAccPct} & \pct{\QFon PopqaRealStrictAccPct} & \pct{\QFon PopqaRealFmtRemPct} & \pct{\QFon PopqaRealHitCallCapPct} & \pct{\QFon ProductsEmptyHitCallCapPct} \\
    Qwen3-8B, no thinking  & \pct{\QEoff PopqaRealAccPct} & \pct{\QEoff PopqaRealStrictAccPct} & \pct{\QEoff PopqaRealFmtRemPct} & \pct{\QEoff PopqaRealHitCallCapPct} & \pct{\QEoff ProductsEmptyHitCallCapPct} \\
    Qwen3-32B, no thinking & \pct{\QToff PopqaRealAccPct} & \pct{\QToff PopqaRealStrictAccPct} & \pct{\QToff PopqaRealFmtRemPct} & \pct{\QToff PopqaRealHitCallCapPct} & \pct{\QToff ProductsEmptyHitCallCapPct} \\
    Hermes-3-8B            & \pct{\Her PopqaRealAccPct} & \pct{\Her PopqaRealStrictAccPct} & \pct{\Her PopqaRealFmtRemPct} & \pct{\Her PopqaRealHitCallCapPct} & \pct{\Her ProductsEmptyHitCallCapPct} \\
    \bottomrule
  \end{tabular}
  \ifaaai\vspace{4pt}\fi
  \caption{\textbf{Use of the format reminder and the call-limit notice, and the effect of the grading rule.} Shares of runs. Facts columns refer to runs with a real result.}
  \label{tab:checks}
\end{table}

\end{document}